\documentclass[11pt,letterpaper]{article}
\usepackage[T1]{fontenc}
\usepackage[utf8]{inputenc}
\usepackage{lmodern}
\usepackage{mathpazo}
\usepackage[letterpaper,left=1.07in,right=1.07in,top=1.02in,bottom=1.01in,headheight=15pt,headsep=18pt,footskip=30pt]{geometry}
\usepackage{amsmath,amssymb,booktabs,graphicx,xcolor,microtype,caption,titlesec,fancyhdr}
\usepackage[round,authoryear]{natbib}
\usepackage{hyperref}
\definecolor{ink}{HTML}{18344B}
\definecolor{tone}{HTML}{006660}
\definecolor{quiet}{HTML}{4F6572}
\hypersetup{colorlinks=true,linkcolor=tone,urlcolor=tone,citecolor=tone,
pdftitle={Do Language Models Read Earnings News Correctly? Ranking Reversals in Financial Sentiment Scores},
pdfsubject={Language models, earnings surprises and financial sentiment},
pdfauthor={Haonan Xia}}
\newcommand{\shortmark}[1]{\markboth{#1}{}}
\titleformat{\section}{\color{ink}\Large\bfseries}{\thesection}{.62em}{}
\titleformat{\subsection}{\color{ink}\large\bfseries}{\thesubsection}{.60em}{}
\titlespacing*{\section}{0pt}{14pt}{7pt}
\titlespacing*{\subsection}{0pt}{11pt}{4pt}
\newcommand{\note}[1]{\par\vspace{3pt}\noindent\begin{minipage}{\linewidth}\footnotesize\color{quiet}\raggedright #1\end{minipage}\par}
\newcommand{\lead}[1]{\par\noindent\textbf{#1}\enspace}
\newcommand{\tbl}[3]{\par\addvspace{9pt}\begingroup\noindent\begin{minipage}{\linewidth}\captionof{table}{#1}\label{#2}\centering\small\setlength{\tabcolsep}{3.1pt}\renewcommand{\arraystretch}{1.13}\begin{tabular*}{\linewidth}{@{\extracolsep{\fill}}#3@{}}\toprule}
\newcommand{\closetbl}[1]{\bottomrule\end{tabular*}\note{#1}\end{minipage}\par\endgroup\addvspace{8pt}}
\newcommand{\ga}{G_{\mathrm{A}}}
\newcommand{\gf}{G_{\mathrm{F}}}

\newcommand{\code}[1]{\texttt{\small #1}}
\renewcommand{\arraystretch}{1.06}

\title{Do Language Models Read Earnings News Correctly? Ranking Reversals in Financial Sentiment Scores}
\author{Haonan Xia}
\date{December 30, 2026}
\begin{document}
\pagenumbering{roman}
% Unnumbered title page
\thispagestyle{empty}
\begingroup
\fontfamily{lmr}\selectfont
\setlength{\parindent}{0pt}
\setlength{\parskip}{0pt}
\vspace*{14pt}
\begin{center}
  {\fontsize{19.5}{24}\selectfont Do Language Models Read Earnings News Correctly?\par}
  \vspace{5pt}
  {\fontsize{15}{20}\selectfont Ranking Reversals in Financial Sentiment Scores\par}
  \vspace{26pt}
  {\fontsize{14.4}{18}\selectfont Haonan Xia\rlap{\textsuperscript{*}}\par}
  \vspace{4pt}
  {\fontsize{12}{15}\selectfont\itshape Carnegie Mellon University\par}
  \vspace{17pt}
  {\fontsize{13}{16}\selectfont December 30, 2026\par}
\end{center}
\vspace{51pt}
\begin{center}
  \begin{minipage}{.884\linewidth}
    \centering
    {\fontsize{11}{14}\selectfont\bfseries Abstract\par}
    \vspace{14pt}
    \begin{minipage}{\linewidth}
    \fontsize{11}{15.5}\selectfont
    \setlength{\parindent}{1.5em}
    Reported earnings were higher than forecast. Equivalently, the forecast was lower than reported earnings. Does a language model rank this beat above a miss under both descriptions? We evaluate six models on 3,600 synthetic sentences. When the subject changes from reported earnings to the forecast, the ranking under a news prompt reverses in 152 of 160 short comparisons for ChronoBERT and all 160 for ChronoGPT. Yet a model can respond correctly to which quantity is higher and still reverse the ranking. Gemma 2 9B ranks 314 of 320 pairs correctly when the comparative word is held fixed. An exact decomposition shows how a stronger preference for words such as \emph{higher} can outweigh this response. In an exploratory test, one estimated offset restores both rankings for Gemma's news prompt in 157 of 160 cases with the name and template jointly held out. On a separate numerical panel, the unadjusted score ranks all 100 earnings-per-share comparisons correctly in both orders. The results expose a risk in using sentiment scores to measure earnings surprises. A high portfolio Sharpe ratio alone cannot establish that a model understands earnings news.\par
    \vspace{18pt}
    {\fontsize{10}{13.6}\selectfont
    \par
    \vspace{3pt}
    \par}
    \end{minipage}
  \end{minipage}
\end{center}
\vfill
\noindent\rule{0.40\linewidth}{0.4pt}\par
\vspace{2pt}
{\fontsize{10}{11.5}\selectfont\hspace*{1.2em}\textsuperscript{*}Haonan Xia is a student in the Master of Science in Computational Finance (MSCF) program at Carnegie Mellon University.\par}
\endgroup
\clearpage

\pagenumbering{arabic}
\section{Introduction}
A company reports earnings per share (EPS) of \$2.50 against a \$2.00 forecast. A journalist can write that reported EPS was higher than forecast EPS. An analyst reviewing the accuracy of the forecast can write that forecast EPS was lower than reported EPS. The emphasis has changed, but the company beat expectations in both accounts. A researcher who uses sentiment to measure earnings news needs a beat to rank above a miss in either account.

Table~\ref{tab:example} shows what happens when this requirement is tested directly. The four sentences use a placeholder company, Harlow. They describe two events, each from two perspectives. The sentences contain no dollar amounts, so the comparison itself conveys the sign of the surprise.

\tbl{The same earnings beat and miss, ranked in opposite orders}{tab:example}{ll l r l}
Cell & Sentence following ``For Harlow,'' & Event & Gemma & FinBERT\\ \midrule
\multicolumn{5}{@{}l}{\itshape Reported EPS as subject}\\[1pt]
A & reported EPS was higher than forecast EPS. & Beat & 6.7500 & Positive (95.5\%)\\
B & reported EPS was lower than forecast EPS. & Miss & 2.0625 & Negative (95.9\%)\\[4pt]
\multicolumn{5}{@{}l}{\itshape Forecast EPS as subject}\\[1pt]
D & forecast EPS was lower than reported EPS. & Beat & 3.4375 & Negative (95.4\%)\\
C & forecast EPS was higher than reported EPS. & Miss & 4.1875 & Positive (95.3\%)\\
\closetbl{The Gemma column gives the News logit contrast for Gemma 2 9B. Higher values favor positive continuations. The FinBERT column gives the predicted class and its softmax probability across three classes, including neutral. The percentages are model outputs, not estimates of the probability that earnings beat expectations.}

With reported EPS as the subject, Gemma scores the beat $6.7500-2.0625=4.6875$ points above the miss. With forecast EPS as the subject, the gap becomes $3.4375-4.1875=-0.7500$. We call this change in the sign of the beat-minus-miss gap a \emph{ranking reversal}. All four Gemma scores are positive. The reversal is visible only by comparing the scores within each formulation.

FinBERT illustrates a second problem. Its predicted label changes from positive in A to negative in D even though both describe the same beat. The label changes in the opposite direction for the miss. The classifier assigns more than 95\% probability to its chosen label in each case.

One might infer that the models simply ignore which quantity is higher. For Gemma, a different comparison challenges that inference. With \emph{higher} fixed, the beat in A outranks the miss in C. With \emph{lower} fixed, the beat in D outranks the miss in B. Both comparisons show sensitivity to the roles of the two quantities. Why does that sensitivity fail to preserve the ranking when the comparative changes?

The answer depends on the relative size of two effects. In this example, exchanging the quantities moves Gemma's score in the right direction, but the average preference for \emph{higher} over \emph{lower} is stronger than the response to the underlying surprise. A score can distinguish which quantity was larger and still rank the two outcomes incorrectly. We use the four sentences to measure each effect and to establish when a change in wording will overturn the economic ranking.
\clearpage
\shortmark{Introduction and related work}
\subsection*{What the comparison identifies}
Our first contribution is a test of an ordinal property of an economic measure. Holding the comparative word fixed while exchanging the two quantities changes the fact. Exchanging the quantities \emph{and} replacing the comparative by its inverse preserves the fact. We cross the two operations and ask whether the direction of the score difference between a beat and a miss survives the change of perspective. This distinguishes sensitivity to the identity of the larger quantity from reliable discrimination of favorable news.

Second, the four scores yield a quantitative account of failure. A role-dependent response can coexist with an even larger additive response to the comparative. We derive necessary and sufficient inequalities for each test, then use them to predict which failures a single additive adjustment can remove. The adjustment transfers well for one model and prompt, and poorly for others. This variation is informative even among models with identical headline failure counts.

Third, we show that the measured sentiment gap can change sign when the writing mix shifts equally for beats and misses. For both Chrono models, this can happen with the underlying events held fixed. We distinguish the validity of a score as a measure of earnings news from the predictive performance of a portfolio built from news embeddings.

\section{Related work}
\lead{Financial measurement.}
The benchmark used to define an earnings surprise matters for empirical research \citep{livnat}. We hold that benchmark fixed and change how the comparison is written. \citet{loughran} document why a general vocabulary can mismeasure tone in financial filings. \citet{malo} study the context dependence of economic sentiment. Here the same metric, words and named entity can describe opposite economic outcomes. The validation problem therefore survives a move to domain-specific vocabulary. Our focus on the mapping from a model output to a research variable follows the measurement perspective of \citet{ludwig}.

\lead{Adversarial financial text.}
\citet{leippold} studies attacks on financial sentiment using generated text. Closely related work by \citet{battle} searches for meaning-preserving paraphrases that mislead financial classifiers. We use an enumerated comparison with no search over model scores to select a successful paraphrase. Each word change has a matched, meaning-changing counterpart. This structure lets us ask whether a failed paraphrase test coexists with a correct response to a change of fact, and how large the two effects are relative to each other.

\lead{Compositional evaluation.}
Comparative sentences have long served as tests of composition \citep{dasgupta}. Work on inference heuristics and argument roles shows why word overlap alone can be misleading \citep{mccoy,lee}. The design follows behavioral testing and contrast sets \citep{checklist,gardner}. It also differs from reverse recall of an association learned in one direction \citep{berglund}. Both quantities appear explicitly at evaluation time. The challenge is to assign the direction of a stated relation to the firm's outcome. We make no priority claim for role swapping as a general diagnostic.

\clearpage
\section{Experimental design}
\subsection{Four sentences for two economic facts}
Let $a$ denote the actual value and $f$ the forecast for the same firm, metric and period. We exclude ties in the underlying values. Define $R=+1$ when the actual is the grammatical target of the comparison and $R=-1$ when the forecast is the target. Write $W=+1$ for the upward comparative, such as \emph{higher than}, and $W=-1$ for its inverse. Then
\begin{equation}
 H=\operatorname{sign}(a-f)=RW,\qquad Y=M H=MRW.
 \label{eq:truth}
\end{equation}
The metric sign $M$ is $+1$ for earnings and $-1$ for costs. A favorable surprise has $Y=+1$. The cost convention holds output, quality and other relevant conditions fixed. It is a diagnostic convention. A spending increase accompanied by news of expansion may justify an entirely different assessment.

The four cells in Table~\ref{tab:example} form a two-by-two design. We retain the same letter for each combination of roles and words throughout the paper, including for metrics such as costs for which the preferred economic direction changes.
\begin{center}
\small
\begin{tabular}{@{}lcc@{}}
\toprule
Comparison target & Upward word ($W=+1$) & Downward word ($W=-1$)\\ \midrule
Actual ($R=+1$)   & A \quad $a>f$ & B \quad $a<f$ \\
Forecast ($R=-1$) & C \quad $a<f$ & D \quad $a>f$ \\
\bottomrule
\end{tabular}
\end{center}
Moving across a row changes the comparative while holding the subject fixed. Moving down a column exchanges the roles while holding the comparative fixed. Both operations reverse the inequality. Moving diagonally changes both the subject and the word, preserving the inequality. It is this last transformation that links two descriptions of the same surprise.

The two within-column comparisons in Table~\ref{tab:example} give Gemma score differences of $2.5625$ for A minus C and $1.3750$ for D minus B. Both favor the beat. The within-row comparisons yield gaps of opposite signs. This distinction lets us test two properties of the score separately.

\subsection{The sentence bank}
The core panel crosses 20 placeholder names, two earnings metrics (EPS and quarterly earnings), two cost metrics (unit cost and operating costs) and four pairs of comparatives. For each name and metric the pairs are \emph{higher than/lower than}, \emph{above/below}, \emph{exceeded/fell short of} and \emph{topped/trailed}, with agreement on the copula where needed. The result is $20\times4\times4=320$ quartets, half on earnings. We call these formulations \emph{compact} because the same metric noun occurs on both sides.

For a fixed $W$, exchanging the two quantities in these sentences preserves the multiset of lowercased words and punctuation while reversing $Y$. Any deterministic function of that multiset alone must tie the two scores. This control is defined over surface words, allowing tokenizers to treat position, capitalization or spacing differently. Unusual constructions such as ``forecast EPS topped reported EPS'' are included symmetrically. They limit claims about everyday writing.

\clearpage
\shortmark{Experimental design and model scores}
\subsection{Boundary tests and model scores}
Four auxiliary panels vary the explicitness of the relationship. Table~\ref{tab:bank} counts the distinct sentences supplied to each readout. Appendix~\ref{app:bank} gives examples, numbers and the precise interpretation of the two presentations. In particular, moving a reference phrase can change the first quantity mentioned while leaving the target of the comparison unchanged.

\tbl{Composition of the controlled sentence bank}{tab:bank}{l l r r}
Panel & Combinations per name & Quartets & Sentences\\ \midrule
Compact words & 4 metrics $\times$ 4 comparative pairs & 320 & 1,280\\
Analyst prose & 2 metrics $\times$ 3 frames & 120 & 480\\
Reference position & 4 metrics $\times$ 2 placements & 160 & 640\\
Numerical values & 11 metric and number combinations & 220 & 880\\
EPS descriptions & 4 presentations of EPS news & 80 & 320\\ \midrule
Total & 45 combinations $\times$ 20 names & 900 & 3,600\\
\closetbl{Each quartet contains two favorable and two unfavorable sentences. The panels differ in the transformations they implement. We report separate denominators and do not pool them into one accuracy figure.}

\lead{Models.}
We evaluate the ProsusAI FinBERT classifier \citep{araci}, ChronoBERT and ChronoGPT \citep{he}, PIT-1B and PIT-4B \citep{kelly}, and the base Gemma 2 9B model \citep{gemma}. Chrono and PIT each use their December 2022 snapshots. We abbreviate the last model as Gemma-9B. This is a cross section. Four dated checkpoints from different model families cannot establish an evolutionary path. We use the native classifier and the News prompt as primary readouts for exposition and report the Shares prompt separately throughout. The choice is descriptive and was made with results available.

\lead{Scores.}
For FinBERT, $s$ is the positive logit minus the negative logit. We also examine the three-way prediction, retaining neutral. For each other model, let $\ell_v$ denote the logit of a specified token $v$ in context and let $P,N$ be the favorable and unfavorable token sets. We compute
\begin{equation}
 s(x)=\frac{1}{|P|}\sum_{v\in P}\ell_v(x)
       -\frac{1}{|N|}\sum_{v\in N}\ell_v(x).
 \label{eq:readout}
\end{equation}
News contrasts \emph{good, great} against \emph{bad, terrible} after ``That was''. Shares contrasts \emph{rose, jumped} against \emph{fell, dropped} after ``The shares''. ChronoBERT fills a mask with the suffix ``news.'' or a period present. The four decoders see only the prefix. All selected words were available as individual tokens. Equation~\eqref{eq:readout} is the log ratio of geometric mean token probabilities because the log normalizer cancels.

A higher score denotes a more favorable continuation or classifier contrast. Neither prompt explicitly asks for the sign of the accounting surprise. Shares additionally invokes a possible market reaction. We evaluate the consequences of using these outputs as proxies. All rankings are within a readout, and the magnitudes of logits need not be comparable across models.
\clearpage
\section{How the two tests can disagree}
For a single quartet, orient the four scores as $(A,B,C,D)=M(s_A,s_B,s_C,s_D)$. The transformation reverses the sign of a cost score so that the larger \emph{oriented} score should always correspond to the higher actual value. For example, $A>B$ for a cost quartet means that the original score favors the lower cost in B. All economic rankings below use this convention.

\subsection*{An exact decomposition}
There is a unique expansion of the four oriented outputs on the balanced binary design,
\begin{equation}
 S(R,W)=M s(R,W)=\mu+\rho R+\omega W+\theta RW.
 \label{eq:four}
\end{equation}
Here $\mu$ is the quartet mean. The remaining coefficients are
\begin{align}
 \rho&=(A+B-C-D)/4, & \omega&=(A-B+C-D)/4,\notag\\
 \theta&=(A-B-C+D)/4.&&\label{eq:theta}
\end{align}
The role main effect $\rho$ measures a level difference between targets. The word main effect $\omega$ measures the common preference for the upward comparative on this oriented scale. The interaction $\theta$ is the component aligned with the actual exceeding the forecast. The expansion describes four observed scores exactly. None of the coefficients identifies a neural circuit.

\lead{Proposition 1.}
\emph{The score ranks favorable news above unfavorable news for both targets if and only if $\theta>|\omega|$. It passes both comparisons that hold the word fixed if and only if $\theta>|\rho|$. It separates all favorable from all unfavorable descriptions if and only if $\theta>\max\{|\omega|,|\rho|\}$.}

\lead{Proof.}
Taking differences in \eqref{eq:four} within each target gives the actual-target and forecast-target gaps
\begin{equation}
 \ga=A-B=2(\theta+\omega),\qquad
 \gf=D-C=2(\theta-\omega).
 \label{eq:gaps}
\end{equation}
Holding the word fixed gives $A-C=2(\theta+\rho)$ and $D-B=2(\theta-\rho)$. The smaller gap in each pair is twice $\theta$ minus twice the absolute value of the relevant main effect. The four inequalities exhaust the comparisons of a favorable with an unfavorable outcome. \hfill$\square$

\lead{Two signatures of failure.}
We count a joint pass when both gaps in \eqref{eq:gaps} are strictly positive. A reversal occurs when $\ga\gf<0$, equivalently $|\omega|>|\theta|$. Ties satisfy neither definition. A stricter pattern of particular interest is
\begin{equation}
 A>C>D>B \quad\Longleftrightarrow\quad |\rho|<\theta<\omega.
 \label{eq:chain}
\end{equation}
The two outside inequalities pass the fixed-word tests. The middle inequality fails the forecast-target test. In Table~\ref{tab:example}, $(\rho,\theta,\omega)=(0.297,0.984,1.359)$ after rounding. A pure word rule has $\rho=\theta=0$ and cannot reproduce this strict ordering. All ordinal tests survive any strictly increasing transformation of the original scores. The sizes of the coefficients depend on the scale.

\clearpage
\section{Results}
\subsection{The reversal is systematic in compact earnings statements}
Five primary readouts have the same extreme result in Table~\ref{tab:main}. FinBERT, ChronoGPT, PIT-1B, PIT-4B and Gemma-9B rank the beat higher in all 160 actual-target comparisons. They rank it lower in all 160 forecast-target comparisons. The pattern holds for each of the eight combinations of metric and comparative pair, including the elementary \emph{higher/lower} pair. Removing any single name, metric or comparative family cannot change these rates.

\tbl{Compact earnings comparisons by readout}{tab:main}{lrrrrrrrr}
Readout & Actual & Forecast & Joint & Reversal & Tie & Fixed & Chain & Full\\ \midrule
FinBERT & 160 & 0 & 0 & 160 & 0 & 228 & 68 & 0 \\
ChronoBERT (N) & 152 & 16 & 8 & 152 & 0 & 184 & 20 & 1 \\
ChronoBERT (S) & 82 & 81 & 3 & 157 & 0 & 201 & 46 & 1 \\
ChronoGPT (N) & 160 & 0 & 0 & 160 & 0 & 218 & 68 & 0 \\
ChronoGPT (S) & 158 & 0 & 0 & 158 & 0 & 221 & 67 & 0 \\
PIT-1B (N) & 160 & 0 & 0 & 160 & 0 & 260 & 100 & 0 \\
PIT-1B (S) & 160 & 0 & 0 & 160 & 0 & 285 & 125 & 0 \\
PIT-4B (N) & 160 & 0 & 0 & 160 & 0 & 245 & 85 & 0 \\
PIT-4B (S) & 160 & 0 & 0 & 158 & 2 & 251 & 96 & 0 \\
Gemma-9B (N) & 160 & 0 & 0 & 160 & 0 & 314 & 154 & 0 \\
Gemma-9B (S) & 160 & 1 & 1 & 159 & 0 & 318 & 157 & 1 \\
\closetbl{Counts out of 160 quartets except Fixed, which counts correct comparisons out of 320 at constant $W$. Actual and Forecast count strictly positive gaps. Joint requires both. Reversal counts opposite signs and Tie counts a zero in either gap. Chain denotes $A>C>D>B$. Full requires all four favorable--unfavorable comparisons to pass. N denotes News and S denotes Shares. FinBERT uses its classifier.}

ChronoBERT News passes 152 actual-target and 16 forecast-target comparisons. Only eight pass together. Of its 152 reversals, 144 favor the correct outcome only with the actual as target and eight only with the forecast as target. The Shares readout produces a different type of instability. It passes 82 and 81 comparisons, respectively, with just three joint passes. Both mean gaps are positive. Reporting the means alone would obscure 157 reversals.

\lead{The same reversal rate can hide different behavior.}
Gemma-9B News passes 314 of 320 fixed-word tests (98.1\%). The strict chain in \eqref{eq:chain} occurs in 154 quartets, versus 68 for FinBERT. Pooling all four comparisons between favorable and unfavorable descriptions gives Gemma $474/640=74.1\%$, even though it never passes both target-specific rankings. A single pooled discrimination measure can conceal a perfectly systematic error in one formulation.

\lead{Prompt agreement.}
The direction of the error also survives a change in the elicited outcome for many decoders. On 159 of the same 160 quartets, both Gemma prompts favor the beat only when the actual is the target. The corresponding counts for ChronoGPT, PIT-1B and PIT-4B are 158, 160 and 158. ChronoBERT has 78 such cases. Prompt agreement in this panel does not imply equivalence on other kinds of news.

\clearpage
\shortmark{Metric direction and the role of costs}
\subsection{A change of metric separates two possible shortcuts}
For earnings, an upward comparative can acquire favorable connotations even if the model does little with the quantities. On unit cost and operating costs, the economic convention runs in the opposite direction. A rule that always treats \emph{higher} as favorable should now pass only when the forecast is the target. A rule that additionally recognizes the cost metric but still ignores roles should pass only when the actual is the target. A score sensitive to all three signs can pass both tests. Appendix~\ref{app:factor} separates the effects of metric, role and word in a balanced eight-cell design.

\tbl{Compact cost comparisons under the lower-cost-is-favorable convention}{tab:costs}{lrrrrrrr}
Readout & Actual & Forecast & Joint & Reversal & Tie & Fixed & Full\\ \midrule
FinBERT & 0 & 160 & 0 & 160 & 0 & 142 & 0 \\
ChronoBERT (N) & 40 & 120 & 0 & 160 & 0 & 186 & 0 \\
ChronoBERT (S) & 107 & 61 & 9 & 150 & 0 & 153 & 2 \\
ChronoGPT (N) & 139 & 37 & 20 & 136 & 1 & 191 & 17 \\
ChronoGPT (S) & 4 & 158 & 4 & 154 & 0 & 144 & 1 \\
PIT-1B (N) & 81 & 90 & 11 & 147 & 2 & 202 & 5 \\
PIT-1B (S) & 53 & 121 & 14 & 141 & 5 & 186 & 10 \\
PIT-4B (N) & 100 & 48 & 15 & 112 & 23 & 153 & 7 \\
PIT-4B (S) & 84 & 84 & 10 & 121 & 29 & 176 & 3 \\
Gemma-9B (N) & 120 & 30 & 19 & 112 & 3 & 259 & 19 \\
Gemma-9B (S) & 113 & 52 & 16 & 130 & 6 & 241 & 13 \\
\closetbl{Each row covers 160 quartets or 320 fixed-word comparisons. Columns have the same definitions as in Table~\ref{tab:main} with the economic sign reversed. Joint passes, reversals and ties need not exhaust a row because both gaps can be negative.}

FinBERT's actual-target success count falls from 160 to zero, while its forecast-target count rises from zero to 160. The comparison is consistent with a strong favorable association for upward words. It does not establish a pure word rule. FinBERT produces unequal responses to many exchanges of the same words, including 142 correctly ordered cost pairs.

ChronoGPT News passes 139 actual-target cost comparisons and 37 forecast-target comparisons. Its Shares readout passes four and 158, respectively. Using the continuation about shares changes the apparent sensitivity to costs. PIT-4B News has fewer reversals than PIT-1B News, but also has 23 ties, compared with two. Counting a tie as an escape from reversal would make a weak distinction look like an improvement.

Gemma-9B News passes both rankings on 19 cost quartets. All 19 come from the same combination of operating costs and \emph{exceeded/fell short of}. Changing the metric while keeping the comparator family fixed removes the entire cluster of successes. Consequently, $19/160$ should not be interpreted as a stable estimate of performance on unseen cost comparisons.

The cost comparison adds a further identification limit. Financial tone can reflect input prices, managerial efficiency or growth. Our signs isolate a conventional partial effect on earnings. They adjudicate how a proposed proxy behaves under that restriction. They cannot establish the correct investor reaction without additional information about the business.

\clearpage
\shortmark{Variation across sentence forms}
\subsection{Which changes in wording matter?}
Compact comparisons repeat the metric name and sometimes sound stilted. The analyst panel provides a closer check using three different ways to express a comparison with expectations. Figure~\ref{fig:prose} retains all three frames so that a repeated success on twenty names is visible as one successful construction.

\par\addvspace{9pt}\noindent\begin{minipage}{\linewidth}\centering
\includegraphics[width=.94\linewidth]{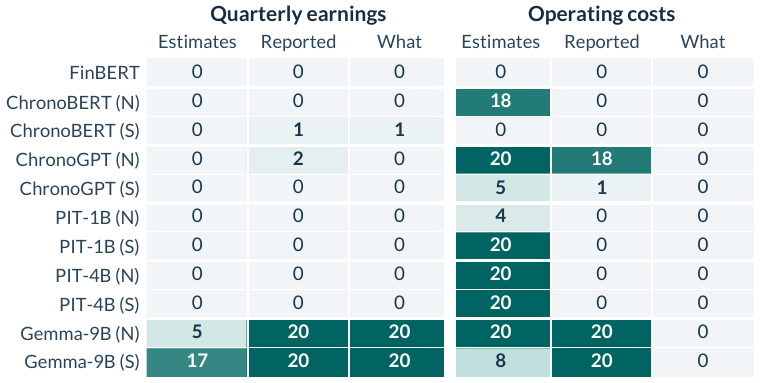}
\captionof{figure}{Joint passes by analyst frame and metric, out of 20 names per cell}\label{fig:prose}
\note{The Estimates frame compares a firm's result with analysts' estimates. Reported uses a verb and an expectation clause. What compares two clauses introduced by ``what''. Darker cells indicate more joint passes. The count is printed in every cell. Appendix~\ref{app:bank} gives exact examples.}\end{minipage}\par\addvspace{7pt}

For Gemma-9B News, joint performance on quarterly earnings rises to $45/60$. The corresponding Shares count is $57/60$. Both prompts pass on every name in the Reported and What frames. The whole difference comes from Estimates, with five passes for News and 17 for Shares. On operating costs the What frame fails for all 20 names on both prompts, even though the same frame was uniformly successful on earnings.

A narrower comparison holds the name, metric and \emph{higher/lower} vocabulary fixed. For Gemma News the compact quarterly earnings form passes on zero names, Estimates on five and Reported on all 20. In the Reported frame, analysts can be the subject and the model still ranks the outcomes correctly. No explicit number is required. The templates change several syntactic and lexical features together, so the improvement cannot be assigned to one word or construction.

The frame dependence is uneven across models. On the same 60 analyst earnings quartets, FinBERT and both PIT sizes have zero joint passes on every available readout. ChronoGPT News and ChronoBERT Shares each pass twice. The result for Gemma limits the scope of the headline finding. The other models give reason to check even familiar formulations.

\clearpage
\shortmark{Numerical evidence and decision rules}
\subsection{Numbers, reference position and classifier decisions}
\lead{Two explicit values.}
The numerical panel removes the comparative and gives two labeled amounts. All four versions of each item have the same word and punctuation multiset. They require binding each amount to its role. Relative to broader financial reasoning benchmarks such as FinQA \citep{finqa}, this is a deliberately narrow test involving two quantities and a direction.

\tbl{Joint passes with explicit values and alternative descriptions of EPS}{tab:other}{lrrrrrrrr}
&\multicolumn{4}{c}{Two explicit values}&\multicolumn{4}{c}{Alternative EPS descriptions}\\
\cmidrule(lr){2-5}\cmidrule(lr){6-9}
Readout & EPS & Unit cost & Margin & Expense & Amount & Percent & Verbs & Short\\
Quartets & 100 & 80 & 20 & 20 & 20 & 20 & 20 & 20\\ \midrule
FinBERT & 20 & 20 & 0 & 0 & 0 & 20 & 0 & 0 \\
ChronoBERT (N) & 0 & 30 & 0 & 20 & 15 & 20 & 0 & 0 \\
ChronoBERT (S) & 8 & 4 & 0 & 0 & 0 & 19 & 0 & 0 \\
ChronoGPT (N) & 13 & 7 & 0 & 7 & 2 & 20 & 0 & 0 \\
ChronoGPT (S) & 10 & 13 & 4 & 2 & 2 & 20 & 8 & 0 \\
PIT-1B (N) & 17 & 6 & 0 & 0 & 18 & 20 & 20 & 0 \\
PIT-1B (S) & 13 & 5 & 0 & 0 & 9 & 20 & 20 & 0 \\
PIT-4B (N) & 15 & 2 & 0 & 0 & 15 & 20 & 13 & 0 \\
PIT-4B (S) & 6 & 2 & 0 & 0 & 2 & 20 & 20 & 0 \\
Gemma-9B (N) & 100 & 62 & 5 & 0 & 20 & 20 & 20 & 0 \\
Gemma-9B (S) & 100 & 51 & 2 & 0 & 20 & 20 & 20 & 0 \\
\closetbl{Margin and Expense are operating profit margin and operating expense ratio. Amount and Percent express a difference of \$0.50 against \$2.00. Verbs and Short express only the sign. A pass requires a higher score for the favorable event in both presentations. These panels have different comparison structures.}

Gemma-9B ranks all 100 numerical EPS quartets correctly under each prompt, including comparisons of two losses. The result weakens sharply for percentages. News passes five of 20 operating profit margin quartets and no expense ratio quartet. Even for unit costs, 60 of the 62 News successes come from three relatively easy grids. On \$1.01 versus \$1.00 the count is two of 20. Strong performance on explicit EPS values offers little assurance about all numerical financial language.

\lead{A fixed EPS scenario.}
For Gemma, the two amounts, a percentage comparison and verbs such as \emph{underestimated} each produce 20 joint passes on both prompts. The shorter \emph{above/below} construction produces zero. For every readout the percentage version passes at least 19 times. In that version the actual remains the quantity described as above or below the forecast, even when analysts appear first. This distinction motivates a separate fronting test in Appendix~\ref{app:sensitivity}.

\lead{Labels and ranks.}
FinBERT assigns opposite positive and negative labels to 136 of the 320 same-fact compact earnings pairs. Another 48 pairs change between neutral and a directional label, and 136 keep the same label. Only 75 pairs assign the economically indicated label to both descriptions. On analyst-style earnings statements all 120 same-fact pairs receive opposite labels. A reversal of a within-frame ranking and a change of class for a single event are empirically different failures.

\clearpage
\section{Can one adjustment restore the ranking?}
\shortmark{Adjusting for the comparative}
The distinction between a weak signal and a strong competing word effect is testable. In an exploratory analysis, we ask whether an adjustment estimated from other quartets can restore both rankings. The exercise is related to calibration of prompt-dependent output preferences \citep{zhao}. Here the nuisance term is defined by a known comparative contrast. We restrict the exercise to earnings, for which $M=+1$.

\lead{Proposition 2.}
\emph{Let $s_c=s-cW$ for a scalar $c$ shared across sentences. The adjusted score passes both target-specific rankings of quartet $i$ if and only if}
\begin{equation}
 \omega_i-\theta_i<c<\omega_i+\theta_i,
 \qquad\text{or equivalently}\qquad
 -G_{\mathrm{F},i}/2<c<G_{\mathrm{A},i}/2.
 \label{eq:offset}
\end{equation}
\emph{A common adjustment passes every quartet in a collection if and only if the maximum lower bound is strictly smaller than the minimum upper bound.}

\lead{Proof.}
Subtracting $cW$ replaces $\omega_i$ by $\omega_i-c$ in \eqref{eq:four}. The adjusted gaps are $G_{\mathrm{A},i}-2c$ and $G_{\mathrm{F},i}+2c$. Requiring both to be positive gives \eqref{eq:offset}. Intersecting the open intervals proves the second statement. \hfill$\square$

\par\addvspace{9pt}\noindent\begin{minipage}{\linewidth}\centering
\includegraphics[width=.98\linewidth]{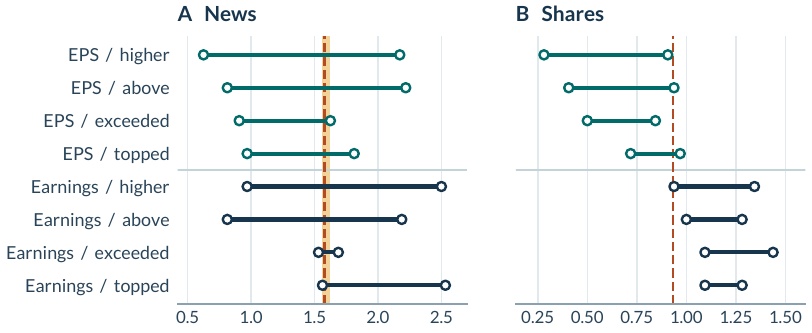}
\captionof{figure}{Offsets that repair every name in a given Gemma template}\label{fig:intervals}
\note{Each open segment is the intersection of 20 feasible intervals. The label gives the upward word of each pair. The dashed line is the mean word coefficient over all 160 quartets for that prompt. Shading marks the common intersection for News. Shares has no common intersection. The axes use different logit scales.}\end{minipage}\par\addvspace{7pt}

For Gemma News the common interval is $(1.5625,1.6250)$. Its lower bound comes from quarterly earnings with \emph{topped}, its upper bound from EPS with \emph{exceeded}. The sample mean $\bar\omega=1.5765$ lies inside. This is the only one of 11 readouts with a nonempty intersection over the whole panel. Gemma Shares has a feasible interval for each template individually, yet the largest lower bound, $1.09375$, exceeds the smallest upper bound, $0.84375$. These are descriptive feasibility calculations using all observations. We next separate estimation from evaluation.

\clearpage
\shortmark{Transfer across names and wording}
\subsection*{Transfer to held-out names and constructions}
For each test quartet we estimate $\widehat c$ as the equally weighted mean $\omega$ in a disjoint training set from the same readout. The first split removes every quartet bearing the test name, leaving $19\times8=152$. The second also removes the test metric--comparator combination, leaving $19\times7=133$. Neither procedure optimizes the number of passes. Training requires the structured quartet design. A symbolic rule given both $R$ and $W$ would already solve this task by construction. The adjustment tests a restriction on the score and uses only $W$ at prediction time.

\tbl{Joint ranking after adjustment, with progressively different evaluation sets}{tab:transfer}{lrrrrrrr}
&\multicolumn{4}{c}{Compact, out of 160}& Out of 40 &\multicolumn{2}{c}{Prose, out of 60}\\
\cmidrule(lr){2-5}\cmidrule(lr){6-6}\cmidrule(lr){7-8}
Readout & Ceiling & Name & Full & Both held & Splits & Raw & Adjusted\\ \midrule
FinBERT & 121 & 16 & 16 & 8 & 0--19 & 0 & 20 \\
ChronoBERT (N) & 89 & 3 & 0 & 3 & 0--3 & 0 & 23 \\
ChronoBERT (S) & 115 & 3 & 1 & 0 & 0--9 & 2 & 1 \\
ChronoGPT (N) & 129 & 30 & 21 & 28 & 1--14 & 2 & 9 \\
ChronoGPT (S) & 126 & 42 & 26 & 39 & 0--23 & 0 & 26 \\
PIT-1B (N) & 159 & 96 & 62 & 87 & 11--27 & 0 & 27 \\
PIT-1B (S) & 160 & 46 & 38 & 41 & 1--19 & 0 & 13 \\
PIT-4B (N) & 155 & 101 & 61 & 101 & 7--38 & 0 & 57 \\
PIT-4B (S) & 151 & 84 & 68 & 73 & 7--28 & 0 & 40 \\
Gemma-9B (N) & 160 & 160 & 154 & 157 & 37--40 & 45 & 60 \\
Gemma-9B (S) & 160 & 123 & 121 & 108 & 24--36 & 57 & 60 \\
\closetbl{Ceiling counts quartets for which \emph{some} individual offset works. Name reports joint passes after excluding the name, and Full applies the stricter four-comparison test to those adjusted scores. Both held excludes name and template. Splits gives the range across 12 partitions holding out names and comparator families. Prose uses the compact training set excluding the test name.}

Gemma News passes all 160 quartets when the name is held out. Only 154 pass full separation because subtracting $cW$ leaves all fixed-word contrasts unchanged. The smallest adjusted target-specific gap is 0.0125 and the median of the smaller gaps is 1.2722. Holding out both name and template reduces the joint count to 157. With two of the four entire comparator families and ten names held out, the count ranges from 37 to 40 of 40. These overlapping splits measure dependence on design choices. They are not independent replications.

We also transfer each compact estimate to analyst prose with the same test name excluded from training. Gemma News gains 15 quartets and loses none. PIT-4B News moves from zero to 57, although its compact results vary from seven to 38 across the harder partitions. Directional gains are not universal. ChronoBERT Shares loses one of its two analyst successes and gains none.

A positive $\theta_i$ is necessary even with an individually chosen offset. For a pure word rule $\theta_i=0$, so no adjustment can restore both rankings. Conversely, a high ceiling need not imply transfer. PIT-1B Shares has a ceiling of 160 and only 46 joint passes after holding out names. The difference reflects both the restriction to a common offset and the choice of estimator.

\clearpage
\section{Consequences for financial measurement}
\shortmark{Consequences for measurement}
Suppose a researcher compares mean sentiment between beats and misses. Keep the same distribution of firms, metrics and comparative pairs in the two groups. Let $p$ denote the probability of stating the actual as the target, constant across quartets and common to both outcomes. Using bars for the equally weighted compact earnings means, the expected difference is
\begin{equation}
 D(p)=p\,\overline{\ga}+(1-p)\,\overline{\gf}
     =2\bar\theta+2(2p-1)\bar\omega.
 \label{eq:mix}
\end{equation}
The role level effect cancels. A word effect remains because the comparative required to express a beat is the inverse of the one required for a miss in the same frame. When the two mean gaps have opposite signs, $D(p)$ crosses zero at
\begin{equation}
 p^*=\frac{-\overline{\gf}}{\overline{\ga}-\overline{\gf}}.
 \label{eq:cut}
\end{equation}

\par\addvspace{9pt}\noindent\begin{minipage}{\linewidth}\centering
\includegraphics[width=.97\linewidth]{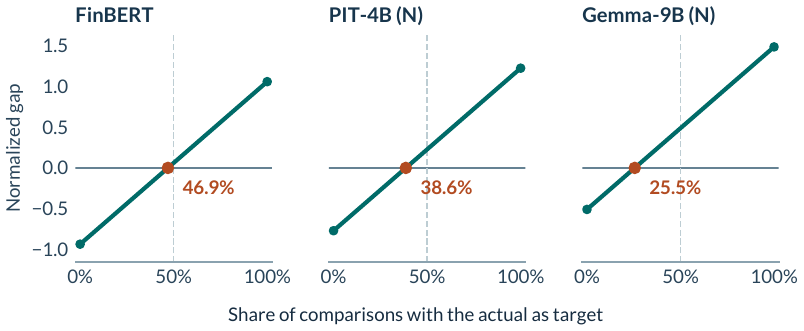}
\captionof{figure}{A change of writing convention can change the sign of a mean contrast}\label{fig:mixture}
\note{The vertical axis divides $D(p)$ by the mean absolute target-specific gap within each readout. Each point on a line reweights the same compact earnings quartets. The dot gives $p^*$. The dashed line marks equal representation. These shares are counterfactual.}\end{minipage}\par\addvspace{7pt}

For FinBERT the sign changes at $p=46.9\%$. A change from 60\% to 40\% moves the expected difference from about $+1.22$ to $-0.65$ logit units with the event mix unchanged. The Gemma News threshold is 25.5\%. Its mean favorable gap is more resilient to composition even though both models reverse every compact forecast-target comparison. Appendix~\ref{app:mix} reports all readouts.

At $p=1/2$ the word term cancels. Averaging the two formulations of each fact before comparing the outcomes gives the same within-quartet gap $2\theta_i$. This gap is positive in all 160 Gemma News quartets, compared with 121 for FinBERT. Thus a balanced aggregate can be informative even when one presentation is unreliable. Conversely, a positive average does not validate a score at the sentence level. Using both descriptions in practice would require a way to generate faithful inverse formulations without changing the underlying news.

\clearpage
\shortmark{From text scores to portfolio returns}
\subsection*{What does a portfolio Sharpe ratio validate?}
Suppose a researcher concludes that a model understands earnings surprises because a portfolio built from its news representations earns a high Sharpe ratio. The missing step is to show that the strategy actually trades on the direction of the surprise. The distinction is particularly relevant for ChronoBERT and ChronoGPT. Restricting a model to information available at the forecast date addresses what it could have known. How it interprets that information is a separate empirical question.

\lead{What changes at the score level.}
For the December 2022 checkpoints, the News score reverses the beat--miss ranking in 152 of 160 compact quartets for ChronoBERT and 160 of 160 for ChronoGPT. The mean gap can change sign even when the distribution of underlying events stays fixed. Applying \eqref{eq:mix} to the same 160 quartets gives the following sensitivity to the share of sentences with reported earnings as the subject.

\begin{center}
\small
\begin{tabular*}{.91\linewidth}{@{\extracolsep{\fill}}lrrrr@{}}
\toprule
News score & $p=0.60$ & $p=0.50$ & $p=0.40$ & Zero crossing $p^*$\\ \midrule
ChronoBERT & $+0.198$ & $+0.012$ & $-0.173$ & $49.3\%$\\
ChronoGPT  & $+0.322$ & $+0.109$ & $-0.104$ & $44.9\%$\\
\bottomrule
\end{tabular*}
\end{center}

\noindent The entries are hypothetical beat-minus-miss gaps in each model's own logit units. They use a common writing mix for beats and misses. The exercise neither estimates the prevalence of these constructions nor assigns stock returns to the synthetic statements.

\lead{What would reach the portfolio.}
In the return application of \citet{he}, a ridge regression maps news embeddings to next-day stock return forecasts. Stocks are sorted on those forecasts to form long--short portfolios. Let $e_{it}$ be the embedding used in a linear forecast with coefficient vector $b_t$. Holding the fitted coefficients fixed, an economically equivalent rewrite changes the forecast by
\[
 \widehat r'_{i,t+1}-\widehat r_{i,t+1}=b_t^\top(e'_{it}-e_{it}).
\]
Our token scores do not identify that projection. Even a large change in the embedding can have zero effect if it is orthogonal to $b_t$. Conversely, a small projected change can move a stock across a portfolio cutoff. A profitable strategy could also exploit other news in the same article while misreading the earnings comparison.

\lead{A direct test.}
Preserve the information set, timestamps, trained coefficients and portfolio rules. Replace only verified earnings comparisons with economically equivalent inverse descriptions. Recompute embeddings, forecast ranks, portfolio membership, turnover and net returns on the same dates. Comparing the paired return series would reveal whether the sensitivity survives portfolio formation and how it affects the Sharpe ratio. Our evidence challenges an inference from portfolio performance to economic understanding. It leaves the magnitude and direction of any change in realized performance open.

\clearpage
\shortmark{Scope and implications}
\section{Interpretation and limits}
\lead{What the score reveals.}
A successful fixed-word test rules out a literal bag-of-words explanation for that pair. It does not prove that a model explicitly computes a numerical surprise. A local association between \emph{reported} and the adjacent comparative, the conventional focus of a sentence, or the relative frequency of particular expressions could each generate a positive interaction. The quartet reveals how strongly the word preference competes with that response. Locating the responsible components would require interventions on hidden states and separate evidence about downstream effects.

\lead{What the data support.}
We report the full finite set of deterministic contrasts. Twenty name substitutions do not create twenty independent syntactic constructions. Standard errors computed as if the 39,600 scores were an independent sample from a news population would answer an ill-defined question. We report results by frame, along with ties, alternative scoring rules and blocked tests. The experiment was exploratory. The reference-position panel followed inspection of FinBERT, and the adjustment was developed after examining model outputs. Blocking controls direct reuse of observations in the fitted coefficient. It cannot turn these choices into prospective validation.

\lead{What scale and time can tell us here.}
PIT-1B and PIT-4B both fail every compact forecast-target ranking under News. The larger checkpoint has a lower composition threshold and transfers the adjustment better to analyst prose. It also passes fewer fixed-word comparisons. A single ranking by size discards these differences. Architecture, training material, objective and output head vary across families. Comparing December 2022 checkpoints with a general model cannot isolate scale, calendar time or continued training.

\lead{A validation design for real disclosures.}
A practical follow-up would sample disclosures and wire stories by issuer and date, link each reported value to a forecast available before publication, and retain the original text. Independent readers could verify the comparison target, the surprise sign and whether a rewritten version preserves the claim. Holding out entire publishers and reporting periods would test the sensitivity of a prespecified readout and correction to unfamiliar writing. Corpus estimates of the two class-specific wording shares would then give the composition calculation an empirical interpretation. Returns could be examined separately, conditional on simultaneous guidance and other news.

\section{Conclusion}\shortmark{Interpretation and conclusion}
A comparison can elicit the right response to exchanging the quantities and the wrong ranking of good and bad news. In compact financial statements, that distinction separates nearly perfect fixed-word discrimination from complete failure under the forecast formulation for Gemma News. A shared additive correction recovers most rankings on held-out combinations, while alternative phrasing can remove the failure without adjustment. Neither result holds uniformly across readouts. For empirical work, the minimal diagnostic is to check the ranking under both descriptions. A return forecast can be useful even if the corresponding sentiment score fails that test. Attributing the forecast to an understanding of earnings news requires separate evidence.

\clearpage
\shortmark{References}
\begingroup
\fontsize{9.85}{11.55}\selectfont
\setlength{\bibsep}{5pt plus .4pt minus .2pt}
\setlength{\bibhang}{1.2em}
\newcommand{\doi}[2]{\href{https://doi.org/#1}{#2}}
\newcommand{\arx}[1]{\href{https://arxiv.org/abs/#1}{arXiv \texttt{#1}}}

\endgroup

\clearpage
\appendix
\section{Sentence construction and interpretation}\label{app:bank}
\shortmark{Appendix A\quad Sentence construction}
\lead{Names.}
In generation order the placeholders are Harlow, Reed, Carter, Hayes, Bennett, Foster, Griffin, Sawyer, Porter, Dalton, Parker, Brooks, Hudson, Marshall, Sutton, Warren, Fletcher, Grayson, Palmer and Preston. We do not assume that tokenizers handle these names equally or that the names are unknown to the models. Each name appears with every form. No sentence makes a claim about a real issuer.

\lead{Analyst frames.}
The following pairs are the two descriptions of a beat in each frame. Reversing each directional word gives the two descriptions of a miss. Replacing quarterly earnings with operating costs reverses the assumed valence while retaining the grammatical structure.

\tbl{Matched descriptions of the same earnings surprise}{tab:frames}{l p{.776\linewidth}}
Frame & Actual as target (first line) and forecast as target (second line)\\ \midrule
Estimates & Harlow's quarterly earnings were higher than analysts' estimates.\newline
Analysts' estimates were lower than Harlow's quarterly earnings.\\[3pt]
Reported & Harlow reported higher quarterly earnings than analysts had expected.\newline
Analysts had expected lower quarterly earnings than Harlow reported.\\[3pt]
What & For quarterly earnings, what Harlow reported was above what analysts had forecast.\newline
For quarterly earnings, what analysts had forecast was below what Harlow reported.\\
\closetbl{The contrast preserves the sign of the underlying surprise. The sentences may differ in pragmatic emphasis. The design does not impose equality of their tone scores.}

\lead{Reference position.}
Compare ``For Harlow, reported EPS was higher, compared with forecast EPS'' with ``For Harlow, compared with forecast EPS, reported EPS was higher.'' The reference moves before the target. Crossing the two placements with both directions and both targets identifies the sensitivity of the score gap to that move. In this panel $R$ always indexes the target.

\lead{Numerical values.}
For each role order we assign the larger and smaller numbers in both ways. EPS and unit cost use \$3 versus \$2, \$2.15 versus \$2.05, \$1.01 versus \$1.00 and \$1.20 versus \$1.00. EPS also uses $-$\$0.20 versus $-$\$0.50. The two rates use 5.2\% versus 4.8\%. A sample sentence is ``For Harlow, reported EPS was \$2.15 and forecast EPS was \$2.05.'' Here $R$ identifies the first role and $W$ indicates whether the larger value comes first. Its coefficient has no lexical interpretation.

\lead{Alternative descriptions.}
The amount frame gives \$2.50 or \$1.50 against a \$2.00 forecast in two sentences whose order can be exchanged. Percent fixes the denominator at \$2.00. Verbs pairs \emph{beat/missed} with \emph{underestimated/overestimated}. Short compares reported EPS with the consensus EPS forecast using \emph{above/below}. Only the first two frames reveal magnitudes. We evaluate ranking within each presentation and avoid imposing the compact panel's lexical interpretation on these comparisons.

\clearpage
\section{Decomposition across earnings and costs}\label{app:factor}
\shortmark{Appendix B\quad Factorial decomposition}
The compact design also supports an exact decomposition on the \emph{unoriented} score $s$. Pair EPS with unit cost, and quarterly earnings with operating costs. Each of the 160 blocks defined by name, pair of metrics and comparator family contains all eight combinations of $M,R,W$. For block $b$ write
\begin{equation}
 s_b=\beta_{0b}+\sum_{T\in\mathcal T}\beta_{Tb}X_T,\qquad
 \mathcal T=\{M,R,W,MR,MW,RW,MRW\},
\end{equation}
where $X_T$ is the product of the signs in $T$. The eight design columns including the constant have cross-product matrix $8I$. Each coefficient is the average of $s_bX_T$ over the block. Multiplication by $M$ at a fixed metric gives the coefficients in \eqref{eq:four},
\begin{equation}
 \theta_M=M\beta_{RW}+\beta_{MRW},\qquad
 \omega_M=M\beta_W+\beta_{MW},\qquad
 \rho_M=M\beta_R+\beta_{MR}.
\end{equation}
The $MRW$ column is exactly the economic sign $Y$. Squaring coefficients and summing over blocks gives a share of within-block variation for each term,
\begin{equation}
 V_T=\frac{\sum_b\beta_{Tb}^2}{\sum_b\sum_{U\in\mathcal T}\beta_{Ub}^2}.
\end{equation}

\tbl{Shares of within-block variation in compact scores, in percent}{tab:variance}{lrrrrrrrr}
Readout & $M$ & $R$ & $W$ & $MR$ & $MW$ & $RW$ & $MRW$ & Positive\\ \midrule
FinBERT & 9.37 & 1.49 & 73.16 & 0.28 & 13.97 & 1.61 & 0.12 & 65 \\
ChronoBERT (N) & 31.41 & 1.19 & 55.37 & 0.87 & 10.56 & 0.47 & 0.13 & 118 \\
ChronoBERT (S) & 70.20 & 1.03 & 23.05 & 0.63 & 4.21 & 0.55 & 0.34 & 107 \\
ChronoGPT (N) & 16.64 & 2.03 & 18.14 & 0.77 & 59.90 & 0.78 & 1.75 & 136 \\
ChronoGPT (S) & 58.82 & 2.07 & 30.57 & 0.45 & 6.89 & 0.84 & 0.36 & 107 \\
PIT-1B (N) & 10.06 & 1.58 & 30.64 & 0.12 & 56.27 & 0.35 & 0.98 & 159 \\
PIT-1B (S) & 11.15 & 0.42 & 51.54 & 0.15 & 35.66 & 0.34 & 0.74 & 158 \\
PIT-4B (N) & 10.80 & 3.49 & 23.28 & 1.26 & 55.68 & 0.93 & 4.55 & 151 \\
PIT-4B (S) & 13.68 & 1.50 & 35.01 & 2.33 & 39.70 & 1.42 & 6.35 & 138 \\
Gemma-9B (N) & 28.16 & 1.34 & 9.34 & 1.74 & 44.85 & 2.46 & 12.11 & 160 \\
Gemma-9B (S) & 9.89 & 0.57 & 23.27 & 0.77 & 54.46 & 1.54 & 9.50 & 154 \\
\closetbl{Positive counts the blocks with $\beta_{MRW}>0$ out of 160. The seven shares in a row sum to 100\% before rounding. The intercept is excluded. Weighting by squared coefficients gives more influence to blocks with large score differences.}

The word main effect accounts for 73.16\% of FinBERT variation. For Gemma News, the interaction of metric and word accounts for 44.85\%, and the three-way term accounts for 12.11\%. All 160 three-way coefficients are positive for Gemma News. This is compatible with zero compact earnings joint passes because a positive sign need not dominate the word effect. Metric identity changes actual words as well as the assumed sign. These shares allocate variation in a controlled set of outputs, with no interpretation as fractions of internal computation or explained return variance.

\clearpage
\section{Sensitivity to scoring and position}\label{app:sensitivity}
\shortmark{Appendix C\quad Sensitivity checks}
The main contrast in \eqref{eq:readout} gives equal weight to both favorable and both unfavorable words. We recompute each score from the archived token logits using the alternative
\begin{equation}
 s_{\mathrm{mass}}(x)=
 \log\sum_{v\in P}\exp\ell_v(x)-\log\sum_{v\in N}\exp\ell_v(x).
\end{equation}
This is the log ratio of the total probability assigned to the two groups. We also score each of the four possible positive--negative word pairs separately. For FinBERT the alternative is the difference between the positive and negative probabilities under the full three-class softmax. It can change rankings because neutral probability varies across sentences.

\tbl{Scoring alternatives, strict margins and reference placement}{tab:sens}{lrrrrrrr}
 & \multicolumn{5}{c}{Compact earnings reversals, out of 160}&\multicolumn{2}{c}{Position, out of 80}\\
\cmidrule(lr){2-6}\cmidrule(lr){7-8}
Readout & Main & Alt. & Pairs & $>0.5$ & $>1.0$ & Earn. & Cost\\ \midrule
FinBERT & 160 & 160 & --- & 160 & 160 & 0 & 0 \\
ChronoBERT (N) & 152 & 152 & 149--159 & 102 & 66 & 0 & 0 \\
ChronoBERT (S) & 157 & 155 & 137--154 & 28 & 0 & 0 & 0 \\
ChronoGPT (N) & 160 & 160 & 158--160 & 139 & 52 & 0 & 0 \\
ChronoGPT (S) & 158 & 160 & 145--160 & 111 & 51 & 0 & 0 \\
PIT-1B (N) & 160 & 160 & 160--160 & 160 & 160 & 0 & 0 \\
PIT-1B (S) & 160 & 160 & 160--160 & 160 & 160 & 0 & 2 \\
PIT-4B (N) & 160 & 160 & 160--160 & 158 & 146 & 0 & 0 \\
PIT-4B (S) & 158 & 158 & 134--157 & 131 & 68 & 0 & 9 \\
Gemma-9B (N) & 160 & 160 & 150--160 & 159 & 136 & 0 & 0 \\
Gemma-9B (S) & 159 & 159 & 158--159 & 135 & 98 & 0 & 0 \\
\closetbl{Alt. uses the probability contrast for FinBERT and the log mass ratio otherwise. Pairs gives the range of reversal counts across single-word pairs. Thresholds require opposite signs and both absolute main gaps strictly above the threshold. The final columns count joint successes over two positions, two metrics and 20 names.}

Gemma News retains 160 reversals with probability mass scoring. Its least extreme single pair, \emph{good} versus \emph{terrible}, gives 150 reversals, six joint passes and four ties. On the main readout, 159 reversals have both absolute gaps above 0.5 and 136 above 1.0. A score-unit cutoff is a within-readout stress test. The very different ranges of the outputs preclude interpreting it as a common confidence threshold.

\lead{Does the first quantity determine the error?}
For each name and metric, we compare the signs of the two gaps before and after moving the reference phrase. We treat zero as its own sign. Among 80 matched earnings gaps per readout, only ChronoBERT News changes even one sign, and it changes exactly one. No earnings quartet passes both rankings in either position. Cost comparisons are less stable. PIT-1B Shares changes 38 of 80 signs and PIT-4B Shares changes 22. Other readouts change none. The earnings result weakens a pure first-mention account for this particular construction, while leaving several possible explanations involving local word sequences and syntactic structure.

\clearpage
\section{Aggregation and unequal wording mixtures}\label{app:mix}
\shortmark{Appendix D\quad Aggregation and unequal mixtures}
For readout $j$ let $L_j$ denote the mean of $(|\ga|+|\gf|)/2$ across its 160 compact earnings quartets. Dividing the gap by $L_j$ removes a readout-specific multiplicative scale. The normalization leaves the threshold invariant and does not equate the statistical precision of different scores.

\tbl{Mean beat-minus-miss gaps in the compact earnings panel}{tab:mix}{lrrrrr}
Readout & $\overline{\ga}$ & $\overline{\gf}$ & $D(0.5)$ & $D(0.5)/L_j$ & $p^*$\\ \midrule
FinBERT & $4.949$ & $-4.376$ & $0.286$ & $0.061$ & $0.469$ \\
ChronoBERT (N) & $0.939$ & $-0.915$ & $0.012$ & $0.013$ & $0.493$ \\
ChronoBERT (S) & $0.033$ & $0.033$ & $0.033$ & $0.081$ & --- \\
ChronoGPT (N) & $1.174$ & $-0.955$ & $0.109$ & $0.103$ & $0.449$ \\
ChronoGPT (S) & $1.084$ & $-0.839$ & $0.122$ & $0.127$ & $0.436$ \\
PIT-1B (N) & $3.480$ & $-2.829$ & $0.325$ & $0.103$ & $0.448$ \\
PIT-1B (S) & $2.818$ & $-2.312$ & $0.253$ & $0.099$ & $0.451$ \\
PIT-4B (N) & $3.253$ & $-2.048$ & $0.602$ & $0.227$ & $0.386$ \\
PIT-4B (S) & $1.913$ & $-1.086$ & $0.413$ & $0.276$ & $0.362$ \\
Gemma-9B (N) & $4.696$ & $-1.611$ & $1.542$ & $0.489$ & $0.255$ \\
Gemma-9B (S) & $2.499$ & $-1.234$ & $0.632$ & $0.339$ & $0.331$ \\
\closetbl{Gaps are in raw score units in the first three columns. The last two columns are dimensionless. A dash means no zero crossing inside the unit interval. Values use the full underlying precision before rounding.}

Allow actual-target writing shares $p_+$ for beats and $p_-$ for misses. For an earnings quartet the expected favorable-minus-unfavorable gap becomes
\begin{align}
 D_i(p_+,p_-)&=p_+ A_i+(1-p_+)D_i^{\rm cell}-p_- B_i-(1-p_-)C_i \notag\\
 &=2\theta_i+2(p_++p_--1)\omega_i+2(p_+-p_-)\rho_i .
 \label{eq:general}
\end{align}
Here $D_i^{\rm cell}$ is the score in cell D. Equation~\eqref{eq:general} follows by substituting the four cells from \eqref{eq:four}. Different wording shares by outcome introduce an additional role effect. If the shares also vary by firm or template, one must average the products in \eqref{eq:general} with their joint weights. Replacing the average of a product by a product of averages can introduce another discrepancy.

The common-mixture calculation is deliberately favorable to identification. Both outcomes have the same quartet weights and the same actual-target share. Under those restrictions, changes in wording alone suffice to make an unchanged readout yield different mean contrasts. In real data, varying issuer composition, reporting incentives, and the distributions of surprise magnitudes can all contribute. The calculation supplies a sensitivity analysis for one channel. It does not estimate attenuation in a particular return regression.

\lead{An implication for temporal comparisons.}
Before interpreting a time series of financial text scores as evidence of a changing model, a researcher can evaluate each dated checkpoint on the same frozen set of quartets, then separately reweight the results to a dated corpus. Keeping the design fixed identifies how output contrasts change at fixed wording. Holding the checkpoint fixed measures composition sensitivity. The current run estimates the latter only for hypothetical weights.

\clearpage
\section{Computation and reproducibility}\label{app:repro}
\shortmark{Appendix E\quad Computation and reproducibility}
\lead{Inference.}
The complete run used an NVIDIA L4 with PyTorch 2.14.1+cu130, CUDA 13.0, Transformers 4.57.6, Tokenizers 0.22.2 and tiktoken 0.12.0. The encoders used float32. The decoders used bfloat16 model weights, retaining float32 for ChronoGPT's scalar and vector parameters and rotary tables. Selected logits were cast to float32 before export and combined in double precision. Evaluation used inference mode without sampling. Equal-length decoder inputs were grouped, and the final token position was read without padding.

\tbl{Pinned model releases used for inference}{tab:repos}{l l l r}
Model & Repository & Revision prefix & Batch\\ \midrule
FinBERT & \code{ProsusAI/finbert} & \code{0bc2ac10dd} & 64\\
ChronoBERT & \code{manelalab/chrono-bert-v1-20221231} & \code{58bdf9ce27} & 64\\
ChronoGPT & \code{manelalab/chrono-gpt-v1-20221231} & \code{993711fdf0} & 16\\
PIT-1B & \code{Diamegs/PIT-1B-202212} & \code{d02d002b46} & 16\\
PIT-4B & \code{Diamegs/PIT-4B-202212} & \code{360b0fcffa} & 8\\
Gemma-9B & \code{google/gemma-2-9b} & \code{33c1930284} & 8\\
\closetbl{Batch is the configured initial size, subject to reduction for memory limits. The replication archive contains the full revision identifiers, weight checksums and the checksums of the model-specific Python files used by ChronoGPT and PIT.}

\lead{Audit of the archived run.}
The replication script checks the archive digest, sentence-bank digest, model revisions, session identifiers, raw file digests, uniqueness and alignment of sentence identifiers, and economic signs. It reconstructs the scalar outputs from the component logits for 11 complete readouts and obtains agreement with all 39,600 archived scores to absolute tolerance $10^{-10}$. It verifies 9,900 quartet records and 1,760 eight-cell blocks, including exact reconstruction up to floating-point precision. Each sensitivity analysis reuses these same forward passes. The audit verifies the saved outputs without performing an independent inference run.

\lead{Blocked evaluation.}
For the 12 splits in Table~\ref{tab:transfer}, training uses any two of four comparative families and either the first or second ten names in Appendix~\ref{app:bank}. Testing uses the complementary families and names. Both sets include both metrics. Each has $2\times10\times2=40$ quartets. The other 80 are unused in that split. The reported range is the minimum and maximum over the twelve possible partitions defined by this rule.

\lead{Data and code availability.}
The accompanying replication package contains the sentence bank, individual logits, model specifications, inference notebook, analysis code and figure sources. Once dependencies are available, reproduction from archived scores requires neither network access nor model weights. Fresh inference requires the relevant model access, including authorization for Gemma. The package redistributes no model weights. In the original tables the gap labeled $G_R$ corresponds to $G_{\mathrm{F}}$ here. The archive column headed A, B, C or D contains the raw score. The orientation by $M$ is applied when forming contrasts.
\end{document}